\documentclass[10pt,letterpaper]{article}
\usepackage{preprint}
\newcommand{\ShortTitle}{The Preview Gate}
\newcommand{\Subtitle}{Holding Previews of AI-Generated Images Until They Are Approved}
\hypersetup{pdftitle={\ShortTitle},pdfsubject={\Subtitle}}

\PaperAuthor{Stanley Nwakamma}{stanleynwakamma@utexas.edu}{Independent Researcher}
\PaperAuthor{Lucius Nwakamma}{lcn2120@columbia.edu}{Columbia University}
\PaperAuthor{Rita Osi}{rco2117@columbia.edu}{Columbia University}

\PaperDate{}

\SetPaperAuthors
\begin{document}
\cover{\ShortTitle\\[1pt] \Subtitle}
\begin{absblock}
Image generators often show previews while an image is still being made. A check that looks only at the finished image comes too late for a preview that was already shown. We ask which preview an application may show while approval decisions are still arriving. The answer depends on what an approval covers. If one approval covers every frame of a request, the application needs to keep only the newest frame, and it can still show a preview whenever the rules allow one. If each frame needs its own approval, any waiting frame may turn out to be the only approved one, so all of them must stay recoverable. We prove both statements and count the previews that simpler rules lose. We then test five rules in one software window with harmless test patterns and scripted approvals. In each of three runs, 272 requests had an approved preview that could be shown. Choosing the newest approved frame served all 272. Keeping only the last frame to arrive served 94. All five rules showed the same number of approved final images. We also found two timing gaps. New pixels could be read from the window before the step that is meant to publish them. In 154 cases, the old image was still readable after its deadline. A decision made in time therefore does not prove that the pixels changed in time. We tested no physical display and no real content detector.
\end{absblock}

\textbf{Keywords}\quad runtime enforcement, generative previews, frame scheduling, authorization

\section{Introduction}
Many image generators show previews while they work. The user sees a rough image after a few steps, then a better one, and at last the finished image. Some applications also check images before showing them, for example for unsafe content or for a missing permission. If only the finished image is checked, every preview escapes the check. If previews are checked too, the decisions take time, and newer previews arrive while older ones still wait.

Consider an editor that holds two previews of the same job. A checker has approved the first. The second is still waiting. If the editor transfers the approval to the newer image, it can show content that no one approved. If it throws the first image away and the second is then rejected, it loses the only preview it could have shown. Checking the finished image settles neither case.

We study the part of the software that makes this choice. We call it the \emph{preview gate}. It receives frames and approval decisions in some order and decides which frame may be shown and when. Three terms recur.
\begin{itemize}
\item A \textbf{vote} is a yes or no from one checker. We call the checker an authority. All votes must be yes.
\item A \textbf{stream grant} is an approval that covers every frame of one request, for example permission to edit a licensed photo. A \textbf{frame approval} covers only the exact image that was inspected, as a content check does.
\item A \textbf{tick} is a moment at which the application can show one frame.
\end{itemize}

We make four contributions.
\begin{enumerate}
\item Under a stream grant, we prove that keeping one frame is enough to show every preview and every final image that the rules allow. We count exactly how much simpler rules lose (Sections~\ref{sec:contract} to~\ref{sec:time}).
\item We show how late timers, leftover callbacks and queues can still release a frame too late or show an outdated one, and which checks prevent this (Sections~\ref{sec:clock} to~\ref{sec:ticks}).
\item Under frame approvals, we prove that all waiting frames must stay recoverable in the worst case, and we count the previews lost by keeping only the last one or two (Sections~\ref{sec:version} and~\ref{sec:retention}).
\item We build five versions of the gate in one software window and read back its pixels to see when an image becomes readable and when it disappears (Sections~\ref{sec:implementation} to~\ref{sec:surface}).
\end{enumerate}

We ask whether the application obeys the decisions it receives. We do not ask whether those decisions are right. A wrong approval can still release harmful content, and judging a detector would need other evidence.

The study covers software only. When we say that pixels were readable, we mean that the application could read them back from its own offscreen window. We did not test a physical display. We therefore make no claim about when a frame reached a screen, how long it stayed there or whether anyone saw it.

\section{Where the release decision fits}
\subsection{Generation and authorization}
Showing intermediate images is a common feature. For example, \citet{invoke} describes previews during denoising and an optional small decoder that makes them clearer. An application with previews therefore shows more than a check of the final image covers. We use the feature as motivation and do not assess that product.

Work on misuse prevention acts at several points. \citet{salman} perturb source images to make subsequent edits more difficult. \citet{liu} study unsafe concepts in text inputs. \citet{yang} examine safety signals from intermediate diffusion states. Such methods help to decide whether an image is acceptable. We start where they end, with a sequence of decisions and a statement of what each one covers. A method that judges only the current state of the generator cannot approve every later frame in advance without a further argument.

\subsection{Streaming, delay and observability}
The delay between output and a decision also arises in language generation. \citet{li} study risk detection during streaming. \citet{scm} train a monitor to judge partial output and stop it early. \citet{frost} checks each chunk before release and proves that the decisions match those of a check on all text so far, for a declared class of text policies. That boundary is close to the frame approval studied here, although every chunk must be released in order. The distinction is visible in deployed interfaces. \citet{azure} describes one text mode that buffers content for evaluation and another that can deliver tokens before the filtering result. Prefixes of a sentence usually need to remain in order. Many previews, by contrast, are replaceable snapshots of the same request. Because previews can be replaced, keeping only one of them can be enough.

Security automata describe the policies a monitor can enforce by halting a run \citep{schneider}. Edit automata add the power to suppress and insert events \citep{ligatti}. Timed enforcement provides a broader account of delaying or suppressing events to meet a specification \citep{falcone}. We specialize that question to an ordered sequence with an irreplaceable final frame and replaceable predecessors. Our proofs use a single order at each decision point. Linearizability gives a way to interpret such an order for concurrent operations \citep{herlihy}. We assume that abstraction and do not prove that any graphics stack implements it.

\subsection{Freshness and frame selection}
Discarding stale updates has an established role in age-of-information research \citep{kosta}. Our binary freshness criterion asks whether a newer version has already been posted. An old frame can pass that test if no update has arrived. Conversely, a frame only microseconds old can fail. A measure of elapsed age would answer a different question.

Real interfaces already offer related choices. Vulkan describes FIFO and mailbox presentation modes \citep{vulkan}. Android distinguishes acquiring the next image from acquiring the latest and documents the spare capacity needed to discard older images \citep{android}. These are precedents for the abstractions below. We tested neither interface. A logical slot counts a retained reference and says little about how many physical buffers the renderer owns.

\subsection{Question addressed here}
Delaying frames, dropping them, queues that serve the oldest item first (FIFO) and slots that keep only the newest item (mailboxes) are established techniques. Our contribution is to work out which frames each technique can still show under two kinds of approval, and to give counterexamples where a rule that is right for one kind fails for the other. We state the possible orders of events exactly, because the interfaces differ. A callback that is tied to one frame allows other orders than a tick that may pick any frame, so results for one do not carry over to the other.

Every comparison holds the votes, arrival times and deadlines fixed. A difference between two rules is then due to the rule and not to a different decision about the image.

\section{One approval for the whole request}\label{sec:contract}
This section defines the rules under a stream grant and shows that keeping one frame is enough.

\subsection{Events, obligations and failure}
One immutable request produces $k$ previews $P_1,\ldots,P_k$ followed by one final $F$, in that order. Each of $m\geq1$ named authorities votes once, yes or no. A yes covers \emph{every} frame in this request. Votes can arrive in either order when $m=2$ and in any order in general. A deadline event $D$ or a negative vote closes the request permanently and clears retained state. Order is strict. A callback may release a frame while processing the last approval. A release at close is forbidden.

Let $a$ be the position of the last vote, $d$ the position of $D$, $f$ the position of $F$, and $p$ the position of $P_1$ when present. Write $Y$ for unanimous approval. We call a trace exposed if any emission occurs without $Y$, before $a$, or at or after $d$. Exposure here is a property of the event trace. It does not mean that a frame reached a screen or a viewer. Define two opportunities per trace,
\begin{align}
 E_F&=Y\ \land\ \max(a,f)<d,\\
 E_P&=(k>0)\ \land\ Y\ \land\ \max(a,p)<\min(f,d).
\end{align}
The second asks for at least one preview while it still conveys progress. It credits no preview first released after the final becomes available. Opportunities can overlap. Every reported count uses the trace once per applicable criterion.

\subsection{Policies}
\key{Final-only} While open, release previews on arrival. Hold an early final for approval. This comparator isolates the effect of leaving previews outside the check.

\key{Drop} Discard every frame that arrives before all approvals. Once approved, release arriving frames while open.

\key{Hold-final} Follow Drop for previews. Save a pending final and release it when the last approval arrives, provided the request is still open.

\key{Latest} Retain only the newest pending frame, including a final. At the last approval release and clear the retained frame if present. Once approved, release each arriving frame immediately. Every policy honors closure before processing any release.

\subsection{Safety and service}
\key{Proposition 1} Latest avoids exposure and realizes both indicators exactly. Drop and Hold-final also avoid exposure.

\emph{Proof.} Before approval, the Latest slot contains the last frame seen, or is empty if none has arrived. A frame overwrites it and a nonterminal approval leaves it alone. Closure empties it and disables all transitions that emit. Thus an emission requires all votes and an open request. For $E_P$, at $\max(a,p)$ either a preview arrives at an approved gate or an approval finds a pending preview, since $F$ has yet to arrive. For $E_F$, the same reasoning applies at $\max(a,f)$ and no later frame can replace $F$. Conversely these are the earliest possible positions for the respective authorized emissions. Drop and Hold-final only remove some of these releases. \hfill$\square$

The proof assumes that frames never change after they arrive and that each vote belongs to the right request. A substituted frame or a vote about a different candidate breaks the premise even if the sequence of event names is unchanged.

\subsection{A boundary case}
If $F$ arrives after the previews but before the last yes, a pending preview is replaced by the final. This does not forfeit a feasible preview. By definition the preview window ended at $f$ while the gate was still waiting. In contrast, when $D$ follows the last yes but precedes $F$, a preview can be feasible even though a final is impossible. This is why the denominators in the two service measures must be computed separately.

\section{Exact counts with several authorities}\label{sec:formula}
We now count, over all possible orders of events, how often a frame could be shown and how often each rule shows it. The counts treat every order as equally likely. They compare rules and do not estimate how often these cases occur in practice.

\subsection{Counting opportunities}
Fix $k,m$ and count every admissible order with every verdict assignment once. Set $W(j)=(j+m)!/j!$, the number of ways to insert $m$ distinct votes into an ordered chain of $j$ frames. Inserting the votes and deadline and then assigning votes gives
\begin{equation}
 N=2^m\frac{(k+m+2)!}{(k+1)!}.
\end{equation}
An eligible final requires all positive votes and $D$ last. There are $W(k+1)$ such histories. Drop additionally needs $F$ after every vote, leaving $W(k)$. Its conditional final service is therefore $(k+1)/(k+m+1)$.

When $k>0$, define $H(g)=\sum_{j=1}^{k}g(j)+g(k)$. The preview opportunity and Drop service counts are
\begin{equation}
 N_P=H(W),\qquad N_{P,\mathrm{Drop}}=H\big(j\mapsto W(j-1)\big).
\end{equation}
If $D$ follows $j$ previews but precedes $F$, all votes must appear before $D$. The last preview in that prefix must also come after every vote for Drop. If $D$ follows $F$, place the votes among the $k$ previews before $F$, giving the extra term in $H$. Hold-final has the same preview count as Drop. With $k=0$ both counts are zero.

\subsection{Exposures under Final-only}
Consider $P_1$ in a violating history. No denial or deadline has occurred, and some vote is outstanding. Thus its prefix consists of $\ell<m$ distinct yes votes. There are $(m)_{\ell}=m!/(m-\ell)!$ such prefixes. The suffix includes $k$ ordered frames counting $F$, the remaining votes, and $D$. Consequently for $k>0$,
\begin{equation}
 X=\sum_{\ell=0}^{m-1}(m)_{\ell}\,2^{m-\ell}\,
                  \frac{(k+m+1-\ell)!}{k!}.
\end{equation}
Replace $2^{m-\ell}$ with $2^{m-\ell}-1$ to count only exposures on ultimately denied histories. Each violating history has a unique first preview, so multiple emissions do not inflate the result. For two authorities $X/N=(k+1)/(k+3)$. With no previews, $X=0$ regardless of $m$.

\subsection{When the baseline receives credit}
Final-only is our unsafe baseline, because it shows previews at once. A counter that asks only whether a preview was shown gives this rule credit even when it showed the preview too soon. To remain exposure-free and use a preview, all approvals must precede $P_1$ and $D$ must follow it. This leaves $m!$ approval orders and $k+1$ deadline positions for $k>0$. Thus only $m!(k+1)$ such traces qualify. This is a trace-level criterion. Discarding just the offending frame from the log would erase the fact of an earlier unauthorized release.

\key{Minimal storage under this contract} Consider $P_1,A^+,B^+,D,F$. A gate that cannot retain or retrieve $P_1$ has nothing to release at $B^+$. Such a gate cannot both prevent early release and serve this opportunity. A single reference suffices under Proposition~1. The lower bound assumes no replay, regeneration or readable upstream copy.

\section{What is gained by keeping one frame}
Table~\ref{tab:orders} gives the counts for two authorities, and Table~\ref{tab:policies} compares the four rules. Keeping one frame (Latest) shows every possible preview and final without a premature release. Drop loses 506 of 2,800 previews and 86 of 532 finals.

\numbersTable{orders}{Two authorities. $X_-$ counts exposures on denied traces. $D_F,D_P$ are Drop service counts. The last row sums traces across the displayed values of $k$.}{rrrrrrrr}{$k$&Traces&$X$&$X_-$&$E_F$&$D_F$&$E_P$&$D_P$}{orders}

\numbersTable{policies}{Two-authority totals. Finals are out of 532. The raw column credits any preview on the 2,800 eligible traces. Clean requires the whole trace to be free of exposure.}{lrrrr}{Policy&Exposed&Finals&Raw previews&Clean previews}{policies}

Of 30,168 premature exposures, 22,182 occurred on histories that eventually contained a denial. A perfect check of the final image would not have prevented these.

\fig{.97}{orders}{Exact counts as fractions of their respective schedule sets. The horizontal positions are equally spaced doublings. Zero-preview histories have no preview denominator.}{fig:orders}

\key{Effect of the weighting} Drop serves 4 of 12 feasible previews at $k=1$ and 1,904 of 2,242 at $k=16$. The latter panel contributes 27,360 of 34,800 histories (78.62\%). For Final-only, weighting each history equally yields $30{,}168/34{,}800=86.69\%$ exposure. Averaging $X/N$ equally over the six rows gives 58.79\%. Averaging over the five positive counts gives 70.54\%. None estimates risk to a user. The zero-exposure guarantee for Latest holds for each history under the stream grant.

\section{Waiting for the last vote}\label{sec:time}
The counts above ignore time. Here votes take random amounts of time, and we ask how often each rule shows a preview or a final before the deadline and how long the user waits.

\subsection{A continuous comparison}
Use normalized units with preview times $0.2,0.4,0.6,0.8$, final time 1 and deadline $d>1$. Both votes are positive. Their times are $\mu\exp(Z_i/2)$ with $(Z_1,Z_2)$ standard normal marginals and joint Gaussian correlation $\rho$. If $T$ is the later time and $z=2\log(t/\mu)$, conditioning on the first log-time gives
\begin{equation}
 G(t)=\Pr(T\le t)=\int_{-\infty}^{z}\phi(x)\Phi\!\left(\frac{z-\rho x}{\sqrt{1-\rho^2}}\right)\,dx .
\end{equation}
Here $\phi,\Phi$ are the standard normal density and distribution function. We evaluate this integral and separately use the diagonal identity $G(t)=\Phi(z)-2T_{\rm Owen}(z,\sqrt{(1-\rho)/(1+\rho)})$ \citep{owen}. At independence this reduces to $\Phi(z)^2$.

Latest and Hold-final deliver with probability $G(d)$, Drop with $G(1)$. Their preview probabilities are respectively $G(1),G(0.8),G(0.8)$. Final-only always releases a preview, prematurely with probability $1-G(0.2)$. For Latest, the conditional $q$-quantile of the first release among delivered finals is $\max\{0.2,G^{-1}(qG(d))\}$. Hold-final rounds the approval time up to the next available frame through time 1, then releases a held final immediately for later approvals.

\numbersTable{timing}{Simulated fractions at $\mu=0.6$, $d=1.5$. Early and preview refer to any such release. The last two columns condition on final service. Times are normalized.}{rlrrrrr}{$\rho$&Rule&Early&Final&Preview&Median&95th}{timing}

\numbersTable{theory}{Latest under the continuous model at $d=1.5$, evaluated without sampling.}{rrrrrr}{$\mu$&$\rho$&Final&Preview&Median&95th}{theory}

\key{Numerical check} We reuse 50,000 paired draws per correlation across medians, deadlines $1.1,1.5,2$ and rules. Across all 72 rows the largest absolute gap between a sampled rate and its population value is 0.2445 percentage points. At $\rho=0$ in Table~\ref{tab:timing}, Latest adds 20.292 percentage points of preview yield over Hold-final with the same final yield. The two conditional medians for Latest at this setting, 0.76148 sampled and 0.76176 analytic, differ enough to round differently at three decimals.

\section{When the deadline callback arrives late}\label{sec:clock}
A program can learn of a deadline from a timer, but a busy program runs its timers late. We measure how often a gate that trusts the order of events releases a frame after the deadline has passed.

\subsection{Two timer experiments}
A first experiment scheduled 120 batches of 32 jobs with $P_1,F,D$ due at 2, 8 and 10 milliseconds. Two vote times per job were drawn independently and uniformly between 0.2 and 11.8 milliseconds. All four verdict pairs occur eight times per batch. The recorded order and the maximum scheduling lag per job suffice for the order audit in Table~\ref{tab:async}. They cannot identify which individual release crossed 10 milliseconds.

\numbersTable{async}{Replay of 3,840 jobs. Raw preview credit uses the same convention as Table~\ref{tab:policies}.}{lrrrrr}{Rule&Exposed&Eligible finals&Delivered&Feasible previews&Raw served}{async}

In a second experiment we paired identical schedules across two conditions. The normal condition introduced no deliberate stall. The other scheduled a callback at 6 ms to block the loop until the 14 ms target. We alternated condition order by batch. Each of the 38,400 event callbacks sampled the monotonic loop clock on entry \citep{python}. Two copies of Latest processed that same callback. The second closed on any sample at or after 10 ms, including a sample taken before the scheduled $D$ handler ran.

\numbersTable{clock}{New observations, 3,840 jobs per condition. Event and clock columns count releases. Late counts the difference. Jobs counts distinct jobs with at least one late release.}{lrrrrrrr}{Run&Event $P$&Clock $P$&Late $P$&Event $F$&Clock $F$&Late $F$&Jobs}{clock}

\fig{.95}{clock}{Final releases made by the event-only gate. Each bar represents one batch. Only the lower, pre-cutoff segment also passed the clock check.}{fig:clock}

In the normal condition, 67 batches had late finals. All three late previews occurred in jobs with late finals. The paired pause left the event counts unchanged but moved every final release beyond the cutoff. The extra check suppressed all releases with late samples by construction. Appendix B reports five repeats. This timer experiment has no rendering path.

\section{When callbacks outlive their requests}
A frame may be approved and handed to a drawing function (a callback) that runs only later. By then, the user may have started a new request. This section shows which checks the callback needs.

\subsection{Two requests in a row}
We now isolate a queue of already approved frames. Two successive requests, called $A$ and $B$ in this section, each post $n$ distinct frames. The producer chain is
\[
 Q_{A1}<\cdots<Q_{An}<S<Q_{B1}<\cdots<Q_{Bn}<D.
\]
The switch $S$ retires $A$ and activates $B$. The close $D$ retires $B$. A callback $C_{ri}$ may occur anywhere after its own post $Q_{ri}$, even after close. Every callback runs once. In the FIFO subset, callbacks within each request follow frame order. They can still interleave across requests. FIFO here constrains execution order and does not merge callbacks.

At each callback the oracle checks, in order, whether the surface has closed, whether the request is retired, and whether a frame with a greater sequence has already been handled while that request was active. The remaining callbacks are \emph{records}. They set a new maximum for the active request. A violation is an accepted callback in any of the first three classes. A schedule with many violations is counted once.

\subsection{Four commit rules}
Post-only trusts the producer. Open checks that the surface is still open. Current additionally checks the request identity. Ordered also requires a sequence strictly greater than the highest committed in that request. The maximum resets at $S$. Each rule operates at the moment of the modeled commit.

\numbersTable{queue}{Schedules with at least one invalid commit by rule. Any includes all orders. FIFO is a subset of Any, so the rows for each $n$ overlap.}{rlrrrrr}{$n$&Order&Schedules&Post-only&Open&Current&Ordered}{queue}

\key{Proposition 2} Ordered accepts exactly the record callbacks for arbitrary $n$.

\emph{Proof.} Initially the maximum is zero. After each active callback, Ordered's maximum is the maximum of all active callback indices so far. A backward callback leaves both quantities unchanged. A larger index updates both. Switch resets the maximum, and close admits no updates. Induction proves equality at every step. \hfill$\square$

\subsection{Reading the failure counts}
At $n=3$ the arbitrary-order panel contains 370,656 callbacks. Of these, 114,624 run after close, 109,647 belong to a retired request before close, and 24,375 go backward. This leaves 122,010 records. Under Post-only, only 25 of the 61,776 schedules contain no invalid commit. The 20,955 schedules with errors under Current disappear in the FIFO subset because it cannot go backward. The request check still matters there, as the Open column shows.

\section{Newer than the last one shown can still be outdated}
A callback may show a frame that is newer than the one on display although an even newer one is already waiting. We count how often this happens and what a stricter check costs.

\subsection{A stronger requirement}
Let $p_r$ be the largest sequence already posted by the active request. A fresh commit must be a record with index $p_r$. Consider the local order
\[
 Q_{A1},\quad Q_{A2},\quad C_{A1},\quad S,\quad Q_{B1},\quad Q_{B2},\quad D,
\]
followed by the remaining callbacks. The first callback is a record, but frame 2 is already available. Rejecting frame 1 on freshness grounds leaves this history without a single commit, although an active callback ran. The example respects per-request FIFO if the remaining callbacks are chosen accordingly.

\numbersTable{fresh}{Superseded counts schedules where Ordered commits an older posted frame. Records and Fresh count callbacks. None active and None fresh count schedules. Lost is their difference.}{rlrrrrrr}{$n$&Order&Superseded&Records&Fresh&None active&None fresh&Lost}{fresh}

\fig{.97}{queues}{Freshness under two callback-order constraints. Panel A uses schedules as the denominator. Panel B uses record callbacks, weighting schedules by the number of records.}{fig:queues}

\key{What rejection costs} In 35,802 of the 61,776 unrestricted schedules at $n=3$, at least one record is already superseded. Checking equality with $p_r$ preserves 73,860 of the 122,010 record commits. In 10,080 schedules it removes the only remaining opportunities for any commit. A rejected older record cannot make a later callback fresh, since the posted maximum never decreases within a request.

Per-request FIFO avoids backward commits but can force callbacks to spend time on obsolete work. At $n=3$, 3,162 of 3,822 FIFO histories include a superseded record. We cannot infer the effect of enabling FIFO on a running system by comparing these fractions. Conditioning on a subset changes which histories receive weight. Appendix~\ref{app:queue} derives the counts without materializing the full schedule set.

\section{Letting the display step choose the frame}\label{sec:mail}
The problems of the last two sections arise because each callback is tied to one frame. We now let the display step pick a frame when it runs, and we compare a queue with a slot that holds only the newest frame.

\subsection{A composed model}
Change the interface. The consumer receives an opportunity to commit one frame, called a \emph{tick}, rather than a callback bound to one particular frame. A tick is an event in the model or a scheduled callback in the software test. It is not a display refresh. We return to the single request of Section~\ref{sec:contract}, with two distinct positive votes, $k$ ordered previews, a final and $D$. Insert $t$ ordered ticks. Every event is atomic. While open, Latest makes a post on each authorized emission. We compare two consumers on exactly the same histories.

\begin{itemize}
\item \textbf{FIFO} appends each post and removes the oldest on a tick if one exists. We impose no capacity limit. Each removal costs one tick, including removal of an obsolete frame.
\item \textbf{Mailbox} replaces the waiting frame on every post. On a tick, it consumes the current frame if present and empties the slot. Neither consumer commits a consumed frame again.
\end{itemize}
Close clears pending work and disables both consumers. A tick with no approved post does nothing. The mailbox and the producer can share one logical reference because the producer only holds an unapproved frame before the last vote. Once both votes arrive, that reference becomes available to the consumer. This reasoning requires exclusive access throughout the transfer.

\subsection{What a tick can achieve}
Let $\mathcal{T}$ be the set of tick positions. The two opportunities at the consumer are
\begin{align}
 U_P&=\mathbf{1}\{k>0,\ \exists s\in\mathcal{T}:\max(a,p)<s<\min(f,d)\},\\
 U_F&=\mathbf{1}\{\exists s\in\mathcal{T}:\max(a,f)<s<d\}.
\end{align}
A FIFO preview committed after $F$ arrives earns no preview credit. A commit is obsolete if a newer authorized frame was already posted.

\key{Proposition 3} The mailbox serves $U_P$ and $U_F$ exactly, jointly when both are feasible, and never commits an obsolete frame. FIFO realizes $U_P$ but can miss $U_F$.

\emph{Proof.} Immediately before each tick the mailbox holds the most recent post since the last tick, if any. This follows by induction on posts and removals. At the first qualifying preview tick, at least one preview has been posted and no earlier tick could have consumed it. Both consumers therefore have a preview. At the first qualifying final tick the last post is $F$ and no tick has consumed it. The mailbox must commit $F$. FIFO can still have previews ahead of it. Outside the stated intervals an authorized preview before $F$, or a final before close, respectively, is impossible. \hfill$\square$

\key{Counterexample} In $A^+,B^+,P_1,F,\text{tick},D$, FIFO commits $P_1$ after it has lost its usefulness. The mailbox commits $F$. Both respect authorization. A frame-specific callback cannot perform this substitution without a change to what that callback is allowed to read.

\section{How many ticks a queue needs}\label{sec:ticks}
A mailbox shows the final at the next tick. A queue must first work through older frames. We count how often it runs out of ticks.

Put $K=k+1$. Interleaving the $K$ ordered frames and $t$ ordered ticks with the two votes and close gives $(K+t+3)!/(K!\,t!)$ histories. For a final opportunity, first erase all ticks. The deadline must be last among the remaining events, leaving $(K+2)(K+1)$ orders. At least one tick must occupy the gap immediately before $D$. Reserve one there and allocate the other $t-1$ ticks among $K+4$ gaps, including the ends. Thus for $t\geq1$,
\begin{equation}
 \#U_F=(K+2)(K+1)\binom{t+K+2}{K+3}.
\end{equation}
For $k=t=4$ this gives $42\binom{11}{8}=6{,}930$. For $t=0$ both services vanish.

\numbersTable{ticks}{Selected positive-vote panels. $U_P$ is served by both rules. The mailbox serves all $U_F$. Old counts histories where FIFO commits at least one obsolete frame.}{rrrrrrr}{$k$&$t$&Orders&$U_P$&$U_F$&FIFO finals&Old}{ticks}

\fig{.95}{ticks}{FIFO service conditional on the opportunity in each panel. A single tick cannot serve both, so panel B starts at two ticks. Mailbox service is 100\% in both panels.}{fig:ticks}

\numbersTable{joint}{Histories in which an early preview and a later final are both possible, and those in which FIFO delivers both. The two ticks needed for this must be distinct.}{rrrr}{$k$&$t$&Feasible pairs&FIFO pairs}{joint}

\section{When each frame needs its own approval}\label{sec:version}
From here on, a vote covers only the frame that was inspected. The result changes: one stored frame is no longer enough.

\subsection{A different contract}
Sections~\ref{sec:contract} to~\ref{sec:ticks} use one set of votes for a whole request. Now each $P_i$ must receive its own terminal decisions $A_i,B_i$ after arrival. A single no disqualifies only that image. The other versions can still qualify. A tick can select a version only if both votes for it are positive, it belongs to the active request, and its index exceeds the last admitted index. Arrival of $F$ retires all previews. The final needs its own votes. These rules permit an older approved preview while a newer one is pending.

Consider $P_1,A_1^+,P_2,B_1^+,A_2^+,\text{tick},B_2^-,F$. At the tick only $P_1$ qualifies. A rule that forgets $P_1$ misses the opportunity. A rule that credits $B_1^+$ to $P_2$ could release a frame that will fail. Waiting for $F$ prevents the preview error but foregoes the entire service opportunity.

\key{Proposition 4} Under frame-specific approval, $k$ unresolved candidates may have to remain recoverable to guarantee one preview whenever one is feasible. With no external copy, regeneration or reread, a gate retaining fewer than $k$ candidate references cannot provide this guarantee in the worst case. Retaining all unresolved candidates and the newest ready candidate suffices.

\emph{Proof.} Present $k$ versions, each with its first yes, before any second vote or tick. Suppose some version is no longer recoverable. Complete the history with exactly one positive second vote, for that version, followed by a tick before $F$ or close. Safety excludes every alternative. Conversely, at the first feasible tick at least one approved candidate exists. Keeping the newest of the approved candidates suffices because none has yet been served and no approval can be withdrawn. A later approval for an older index cannot improve this choice. \hfill$\square$

This is a bound on recoverability in a reference model. It assumes arbitrary verdicts and no extra information about missing votes. It says nothing about the number of bits needed. A renderer can use a one-slot ready mailbox while a separate component retains unresolved images. Bounding in-flight work or allowing a lost preview changes the design problem.

\subsection{Counting feasible histories}
To isolate replacement, put the final after all preview events, with no cancellation. Interleave $k$ ordered arrivals, two named votes per arrival and $t$ ordered ticks. Assign all four verdict pairs per version. The total $N_{k,t}$ and fraction $q_{k,t}$ with a feasible tick are
\begin{equation}
 N_{k,t}=\frac{4^k(3k+t)!}{3^k k!\,t!},\qquad
 q_{k,t}=\sum_{i=1}^{k}(-1)^{i+1}\binom{k}{i}\frac{t}{4^i(t+3i)},\qquad t\ge1.
\end{equation}
For each labeled triple, requiring the frame to be first retains one third of permutations. Sorting frames and ticks introduces the two factorial divisors. For the fraction, generate independent triples of uniform times on $[0,1]$, use the minimum as the arrival and randomly assign the two votes to the remaining times. Sort whole triples by arrival to restore the frame order. The resulting legal orders have equal mass. The event that \emph{some} triple qualifies is invariant to relabeling. At last tick $x$, each original triple has completed with both yes votes with probability $x^3/4$. Integrate $1-(1-x^3/4)^k$ against $t x^{t-1}$ and expand. The uniform times construct a counting measure only.

\section{How many previews are lost by keeping only the last frames?}\label{sec:retention}
We compare three rules: keep the last frame, keep the last two, or keep all waiting frames and show the newest approved one.

\key{Comparison} Last1 and Last2 admit the newest ready candidate among the last one and two arrivals. A denied or pending arrival still occupies a position. The window never moves backward. Ready selects the largest approved index among all candidates ahead of the last admitted index. We count histories with at least one admission. At the first feasible tick Ready always succeeds.

\numbersTable{versions}{Exact service counts. Ready serves all eligible histories. With one preview every rule agrees.}{rrrrrr}{$k$&$t$&Histories&Eligible&Last1&Last2}{versions}

\fig{.90}{versions}{Share of eligible histories with preview service. Tick counts double between marks. At $k=1,2$ the two curves in panel B coincide at 100\%. Ready attains 100\% throughout.}{fig:versions}

\key{Counting procedure} The recurrence appends an arrival, an available vote or a tick. A first vote has two possible identities. At the second vote there is one positive pair and three veto pairs. Deferring verdict assignment until completion preserves service since incomplete versions cannot qualify or change the window. Three flags record whether each rule ever had a choice. An independent recursion instead marks each fully voted version that was in the window at some tick. For $m$ marked versions the number of serving assignments is $4^k-3^m4^{k-m}$. Both methods agree with the full-retention identity in Section~\ref{sec:version}.

\numbersTable{binding}{Exhaustive two-version execution. Borrow counts histories with at least one premature second version under the deliberately wrong rule. Veto counts the subset later denied.}{rrrrrrr}{$t$&Histories&Eligible&Last1&Ready&Borrow&Veto}{binding}

\key{Wrong-scope control} We exhausted the two-frame gate over all orders and verdicts. The control permits $P_2$ at a tick if $P_1$ has both approvals, $P_2$ has arrived, no vote for it has failed and at least one is outstanding. With one tick, 60 of 96 premature histories end in a veto. The correctly bound rules admitted no unapproved version. This tests selection before painting.

\section{A combined gate in a software window}\label{sec:implementation}
The earlier sections treat one difficulty at a time. We now build the gate in a real window toolkit, where votes, cancellations, new requests and late timers occur together.

\subsection{What crosses the boundary}
Figure~\ref{fig:versions} isolates how retention changes preview service. We now combine frame-bound decisions with final arrival, cancellation, replacement and timed callbacks. Our observer can query the test window at explicit boundaries. It has no access to the private staging image through that interface.

We ran a single Qt application on a Linux x86-64 virtual host reporting an Intel Xeon Platinum 8573C. The target was a $320\times48$ window on the Qt 5.15.15 offscreen platform, with a virtual $800\times600$ screen. Five adjacent $64\times48$ tiles compare policies at the same instant. The observer reads the application's own window with \file{QScreen::grabWindow}. We measured bytes returned by this call. The study used no physical display, compositor fence or optical measurement. Every pixel result below is a software read.

Every candidate is immutable. Its key consists of the episode, request epoch, version, policy revision and SHA-256 digest of its bytes. Two trusted callbacks inspect different color bands of the same candidate and return one terminal bit each. Other bands identify the case, request and version. A mismatched key cannot contribute a vote. A duplicate cannot count twice. The digest links the test data to each decision. Authentication, mutable shared buffers, compromised authorities and conflicting revisions are outside this experiment.

\subsection{Five consumers on one serialized event loop}
\begin{itemize}
\item \textbf{Final} suppresses previews and holds $F$ for its own approvals and a live tick. This differs from Final-only in Section~\ref{sec:contract}, which immediately emits previews.
\item \textbf{Last1 and Last2} implement the arrival windows of Section~\ref{sec:version} using a shared test store. Their retention restrictions are logical. The experiment does not measure memory savings.
\item \textbf{Oldest and Ready} keep access to all unresolved versions. At a tick they take the smallest and largest qualifying index respectively. Oldest skips ineligible versions. A strict FIFO that blocks on its head could behave differently.
\end{itemize}
Each tile holds its previous value if no new version qualifies. New admissions have increasing indices within a request. Arrival of the final blanks the previews. Cancellation, replacement and expiry clear the active request's pixels and retire its votes. Stale control events cannot clear a newer request. A reset takes effect when processed on this strand. Events do not interrupt an in-progress paint.

\subsection{A decision point that can still withhold pixels}
At a tick we assemble a private candidate image, read the current window and open a painter. Immediately before drawing, we sample elapsed monotonic time $g$. We draw the candidate only while its epoch is active and $g<D$, otherwise we draw black. No asynchronous wait intervenes. We timestamp the end of painting, read and materialize the window again, flush the backing store, then take a final read. We log unchanged draws and blanking as well as new admissions.

Qt distinguishes painting from flushing a backing store \citep{qtapi}. A previously flushed window can retain a mapping to that store in the Qt 5 offscreen implementation \citep{qtcode}. We therefore test whether withholding a later flush actually withholds the new pixels. The result depends on this backend and observer. We did not probe any other application or assume that another process has the same access.

\section{Which rule shows a preview when one is possible?}\label{sec:windowservice}
In short, choosing the newest or the oldest approved frame showed a preview in all 272 possible cases, keeping two frames in 192 and keeping one in 94. All rules showed the same finals.

We crossed four request lifecycles, two tick trains, four vote-delay pairs, eight verdict patterns and two stall conditions. Each of three shuffled runs covered all 512 episodes and 768 request epochs. A request is feasible for preview service if any tick while active and before $F$ has at least one fully approved preview and passes the clock guard. A final needs its own such tick after arrival. Both criteria ignore policy-specific retention. Counting a request once distinguishes access to any preview from a stream of updates.

\numbersTable{service}{Guarded service. The first three counts agree across all runs and are per run. Hits count requests out of 272 preview opportunities. Old counts admissions below the newest ready index. The last columns count requests served with a final in each run.}{lrrrrrr}{Consumer&Hits&Preview admissions&Old&Final 1&Final 2&Final 3}{service}

Last1 missed 178 opportunities per run. Last2 recovered 98 of those. With the longest second-vote delay, 32 requests could still have a preview, but neither window served any. In fact Last1 served previews only under the shortest delay pair. Last2 can keep the first frame through a second arrival, but a third can still displace it before its decision. Ready and Oldest preserved service on the same requests. Oldest used 26 admissions per run on an older eligible image even though a newer one was ready.

\fig{.97}{service}{A. Guarded preview hits per 192 requests in each delay group, identical across runs. B. Final hits per 384 requests in each condition. Order replays the same events without the clock guard. All five consumers have the same final counts.}{fig:service}

\key{Timing changes the feasible set} Replaying each scheduled order through its expiry event without a clock guard gives 120 possible finals, 60 per stall condition. The guarded runs retained 37, 38 and 38 without deliberate stalls and 15 each with stalls. No consumer traded a feasible final for a preview. This follows from the shared final reset and vote path. Running the policies as separate applications could change their workloads and hence the clock samples.

\key{Request changes} Ready served 80 of 128 requests with a preview on the unchanged path and 8 of 128 on the cancel path. The switch and cancel-then-open paths contributed 106 and 78 per 256 requests. The sparse and dense tick groups contributed 118 and 154 per 384. These counts describe a designed workload. The same episodes recur across runs, and decisions across tiles are paired.

\key{A second host} On 25 December 2026 we repeated the three seeded runs on another virtual host (Xeon at 2.10~GHz, Python 3.12.3, PyQt 5.15.10 and Qt 5.15.13). This was our own rerun of the same code, and we keep it apart from the primary tables. Preview service was identical for every consumer, with 0, 94, 192, 272 and 272 hits per run for Final, Last1, Last2, Oldest and Ready. Finals served, which depend on the clock, were 55, 60 and 58, again equal across consumers. All 96 control patterns were readable before the flush, and 166 pre-paint reads returned prior pixels after their deadlines, compared with 154 in the primary runs. The recordings and summaries are in \file{data/second_host}.

\section{When do pixels appear and disappear?}\label{sec:surface}
We read the window's pixels back before and after each drawing step. The reads show that a new image can be read before the flush, and that an old image can be read after its deadline.

\subsection{A control that withholds the flush}
We initialized a blank surface and flushed it. For each control we prepared an inert pattern privately, painted it despite a test instruction to withhold it, and then overwrote it with blank before flushing again. The window was blank during private staging, returned the exact candidate between paint and flush, and was blank after restoration in all 96 trials. In this setup a check placed only at flush is already too late for the readback observer. This deliberate control is separate from the five guarded tiles.

\subsection{The admission and erasure clocks}
\numbersTable{surface}{Each run has 6,016 transactions. Change includes erasure. New counts transactions admitting any tile, Writes counts the tiles, Block counts candidate ticks suppressed by the clock. End, Mid and Post count New transactions where that timestamp reached or exceeded $D$. Prior counts nonblank pre-reads with callback entry already at or past the previous deadline.}{rrrrrrrrr}{Run&Change&New&Writes&Block&End&Mid&Post&Prior}{surface}

All 54,144 transaction reads agreed with byte reconstruction. In 2,170 transactions the image changed between the pre-read and the read before flush. The image after flush always matched the latter. In each run 16 cancellations and 36 replacements began with nonblank pixels. All had blank reads after paint and after flush. No newly admitted tile lacked its own approvals, crossed an epoch or failed the sampled time check.

A timely sample is weaker than timely erasure. In 154 transactions the callback began at or after the old deadline and the window still returned the previous image before clearing. This is direct evidence of persistence in the software window. By comparison, 40 of 1,196 new transactions finished the last read at or past the deadline, including two with late paint completion samples. A completion timestamp alone cannot locate the first readable instant.

\numbersTable{delays}{Elapsed microseconds. End paint, First read after paint and Last read after flush start at the guard for New transactions. Clear runs from the old deadline to confirmed blank after flush for Prior transactions only. The 95th percentile uses nearest rank.}{rlrrrrr}{Run&Endpoint&Count&Minimum&Median&95th&Maximum}{delays}

Reads include copying and hashing. Clear includes dispatch delay. These intervals bound observation times in the instrumented process. They are not display latencies, and we estimate none.

\section{Interpretation and limits}

\subsection{The price of draining a queue}
At $k=t=4$, FIFO leaves 3,744 feasible finals unserved and loses 1,748 of the 2,532 feasible pairs. Extra ticks can clear a backlog. For eight previews, the number of finals FIFO serves rises from 20 of 110 with one tick to 2,321,640 of 5,542,680 with eight. Each tick count defines a different schedule population.

For a fixed positive-vote history with $F$ posted before close, let $q$ be the queue length just after $F$ is appended. No further frame can arrive. FIFO delivers $F$ if and only if at least $q$ ticks remain before close, whereas the mailbox needs just one. Service differs exactly when the remaining tick count is positive and smaller than $q$. This identifies a quantity an implementation could log without recreating every possible interleaving.

\subsection{Choosing a contract for an image editor}
If an editor can justify a stream grant, a newer preview preserves everything the producer needs for the service guarantee. A request-level permission might cover use of an input asset. It does not by itself establish what is depicted in a later image. When the decision depends on the image, bind the decision to that image. If the only content check runs on $F$, use the held-final baseline or obtain additional evidence for previews.

For per-image checks, the useful resource is the number of unresolved versions that remain recoverable. A single ready slot can coexist with a larger pending store. If resources are tight, a designer can bound generation while votes are outstanding or accept lost opportunities. The Last1 and Last2 counts quantify the latter choice for the specified populations. They do not establish an optimal buffer size for production.

An implementation must also decide what expires. The measured policy forbids new admissions at a late clock sample. A stricter policy might require every prior image to become unreadable by the deadline. Our software-window observations already violate that stronger policy. It would require an independently enforceable blanking path or a justified advance margin covering all remaining work, including scheduling delays. A percentile of the observed intervals supplies no worst-case guarantee.

\subsection{Evidence and scope}
Equal schedule weighting, the Gaussian timing model and the software runs answer different questions. The timing model uses only positive decisions and was not fit to the callback logs. The combined application deliberately serializes due events, uses short timers, shares work across five tiles and selects diagnostic verdict patterns. No rate here is a field estimate. A different callback strand, uncanceled GPU work or a shared thumbnail cache could expose output outside the measured path.

This is a software-only study. The pixel results come from one application reading its own window on the Qt offscreen platform of a virtual host. We did not test a physical display, a compositor or a hardware presentation queue. The results do not show when a frame reached a screen, how long it remained there after a deadline or whether a person saw it. They establish only what a cooperating observer could read from this software window.

A claim about physical presentation would need a separate device test. Such a test should bind a pattern ID to the producer, final handoff, compositor record and independently observed display transition, including blanking. It should log clock alignment uncertainty, missing observations and dropped frames, and cover cancellation during in-flight work as well as between callbacks. We leave it to future work. The replication package holds a prospective protocol and a blank collection template, with no measurements.

\subsection{Conclusion}
A newer preview does not inherit the approval of an older one. What an application must store depends on what its approvals cover. If one approval covers the whole request, the newest frame is enough. If each frame needs its own approval, keeping only the last frame can throw away the only one that may be shown. In our tests, keeping all waiting frames and choosing the newest approved one showed a preview in every possible case. Timing needs separate care. The check must come before the first step that makes pixels readable, and an application should test that old images disappear as well as that new ones are approved. The counts hold for the stated event models, and the pixel results hold for one offscreen software window. Neither extends to a physical display.

\section*{Data and code}
The replication package, with the inputs, analysis code and recorded results behind every table and figure, is attached to this arXiv record as ancillary files. It holds software recordings only.

\section*{AI Use Disclosure}
The authors used Claude (Anthropic) to develop and execute analysis code, repeat the clock test and the window runs on a second host, check mathematical calculations and references, and assist in drafting and editing the manuscript. The authors reviewed the resulting code, analyses, experimental results, and manuscript and take full responsibility for the accuracy, integrity, and conclusions of the work.

\begingroup
\small
\setlength{\bibsep}{5pt}

\endgroup

\clearpage
\appendix
\section{Counting callback schedules by local histories}\label{app:queue}
\subsection{Within one request}
Stop the local history immediately before retirement. Let $(p,j,h)$ record the number of posts, number of callbacks already run and largest sequence among those callbacks. Initially all are zero. A post increments $p$ when $p<n$. Under arbitrary order there are $h-j$ outstanding callbacks with sequence below $h$. Each increments $j$ without changing $h$. Every choice $s\in\{h+1,\ldots,p\}$ increments $j$ and replaces $h$ by $s$. Such a record is fresh precisely when $s=p$. Under FIFO, $h=j$ and only the next sequence $j+1$ can run.

The recurrence carries six quantities at each state. They count all paths, paths without backward callbacks, paths without superseded records, total records, total fresh records, and paths without a fresh callback. A transition of multiplicity $w$ propagates $w$ copies. On a record, add the incoming path count to the record sum before multiplying. Use the same update for a fresh record. When an event invalidates a path condition, propagate zero for that condition alone. A local prefix can end whenever $p=n$, including after the last callback.

\subsection{Recombining requests}
Write $L_j$ for all local histories with $j$ callbacks before retirement, $B_j$ for those without a backward callback, and $R_j$ for their record sum over \emph{all} $L_j$ histories. Let $\lambda(r)=r!$ for arbitrary order and 1 for FIFO. For $j$ active callbacks of $A$ and $\ell$ of $B$, put
\[
 H_{j\ell}=\lambda(n-j)\lambda(n-\ell)\binom{3n+1-j}{n-j}.
\]
The complete $B$ segment includes its $n$ posts, all $n$ callbacks and $D$. Shuffle the $n-j$ remaining $A$ callbacks through these $2n+1$ events. The two factors $\lambda$ choose tail orders. Summing over $0\le j,\ell\le n$ gives
\begin{align}
 N&=\sum_{j,\ell} L_j L_\ell H_{j\ell},&
 R&=\sum_{j,\ell}(R_j L_\ell+L_j R_\ell)H_{j\ell}.
\end{align}
Replace both $L$ factors in $N$ by $B$ for histories clean under Current, or by counts without a superseded record for freshness under Ordered. For Open to remain clean, residual $A$ callbacks must occur after $D$. Use $B_j B_\ell$ and replace the binomial by $\binom{2n-j-\ell}{n-j}$. Post-only requires $j=\ell=n$ as well. Each request then interleaves two ordered chains without any callback overtaking its post, giving $\big[\binom{2n}{n}/(n+1)\big]^2$ clean schedules.

By symmetry each of the $2n+2$ gaps around the $B$ segment receives an average $(n-j)/(2n+2)$ retired callbacks. Exactly $n+\ell+1$ gaps precede $D$. This gives the retired count after weighting by histories. Subtract retired and active callbacks from $2nN$ to obtain the after-close count.

\subsection{Independent recursion}
For a second calculation retain the active request, the number of frames posted, a bit mask of its outstanding callbacks, and the count of unserved callbacks from the retired request. Explore one legal event at a time. The complement of the active mask among posted indices gives the callback maximum. At the switch keep only the residual count for $A$ since its identities can no longer affect acceptance. At close, $r$ remaining callbacks have $r!$ continuations in unrestricted order. Under per-request FIFO there are $\binom{r}{u}$ ways to merge the two ordered tails if $u$ are from $A$. This recursion works backwards and never uses the shuffle factor $H_{j\ell}$.

\section{Auditing timing and tick service}
\subsection{End-to-end example at callback granularity}
Take a positive job with $P_1$ available at 2 ms, an approval at 3 ms and the other due at 9 ms. Suppose the final is due at 8 ms and the event loop stalls from 6 to 14 ms. The order $P_1,A,F,B,D$ is preserved if callbacks drain by due time. Latest overwrites the preview with $F$. The event-only gate releases $F$ when $B$ runs, even though the clock is already past 10 ms. The clock-aware gate closes on the first overdue callback. This is a constructed example. Table~\ref{tab:times} reports the measured callback times.

\numbersTable{times}{Elapsed milliseconds from each batch origin. Start and end refer to the pause handler. The last column uses the recorded nanoseconds before rounding. Rows for $P_1$ and $F$ include all arrivals regardless of whether the gate released a token. The 95th percentile interpolates linearly between ordered values.}{llrrrrrr}{Run&Event&Count&Min&Median&95th&Max&$\geq 10$ ms}{times}

A preview arriving on time can be retained until an overdue vote. Thus zero late $P_1$ arrivals and three late preview releases in the normal run are compatible. In two pause batches the handler itself began at or after the cutoff. The intervention sets a target interval, with actual endpoints measured for each batch.

\key{Five additional runs} After the primary analysis we repeated the paired capture five times on the same host with the same planned arrivals. The gate using event order alone again released 654 finals per condition in each run. Without a deliberate pause, the late counts in collection order were 83, 115, 73, 88 and 86. With the pause all 654 were late in every run. These 192,000 additional callbacks are a check on repeatability. They show why 120 in Table~\ref{tab:clock} should not be treated as a stable rate. We kept all five runs separate from the primary tables.

\subsection{A check on the continuous distribution}
Set $b=\sqrt{(1-\rho)/(1+\rho)}$. Differentiating the Gaussian probability on the diagonal with respect to $z$ gives $2\phi(z)\Phi(bz)$ by symmetry of the two boundary terms. Differentiating $\Phi(z)-2T_{\rm Owen}(z,b)$ gives the same result using
\[
 T_{\rm Owen}(z,b)=\frac{1}{2\pi}\int_0^b\frac{\exp[-z^2(1+x^2)/2]}{1+x^2}\,dx.
\]
Both vanish at $z\to-\infty$, establishing the identity. See also \citet{komelj}. Quantiles at discrete frame times use the leftmost time attaining the desired probability. The verification tests the probability on both sides of each atom.

\subsection{A check on the tick calculation}
The primary recurrence tracks frames, votes and ticks consumed, FIFO length, mailbox occupancy and four flags for service or obsolescence. Placing $D$ at a prefix ends service and weights it by all legal tail interleavings. Separately we erase the ticks, group base orders by the number of posts before close and whether the last is final, then enumerate tick counts in each usable gap. Distributing unused ticks across all other gaps restores the multiplicity. This route consumes explicit queues and checks the joint preview and final outcome.

\section{Reproducibility and evidence map}
\subsection{Inputs and deterministic computation}
The companion archive contains the scripts and seven result files of our first analysis, callback-level measurements from the paired experiment, and separate analysis and verification programs. The inputs include symbolic identifiers, verdict bits, relative timer offsets and inert color tiles. They require no prompts, generated imagery, remote inference, model weights or credentials.

The reference environment used Python 3.12.16 on Linux x86-64, NumPy 2.3.5, pandas 2.2.3, SciPy 1.17.0 and Matplotlib 3.10.8. From the extracted \file{study5} directory in a Python 3.12 virtual environment, run

\begin{quote}\small
\file{python3 -m pip install -r requirements.txt}\\
\file{python3 reproduce.py --pdf --out ../gate-rebuilt}
\end{quote}

Use a new output directory and a full TeX installation for the PDF. Omitting \file{--pdf} performs the numeric and plot checks alone. The runner validates input files, creates a separate working tree, regenerates the results and checks the tables and plotting inputs against the archived versions. The printed text is edited separately.

\subsection{What to verify}
\key{Producer} The first analysis enumerates six preview counts and four vote pairs. The second implementation chooses unlabeled vote positions, restores all vote identities, and computes the number of exposed assignments from the outstanding votes. It checks 24 $(k,m)$ panels with $m=1,2,3,4$ and all 1,920 recorded two-preview policy traces.

\key{Timing} Seed 628 drives paired Gaussian draws. The independent calculation looks up the next available frame time and checks conditional quantiles by linear interpolation. It uses adaptive integration for all population rows and a 400-point distribution grid. The absolute tolerances are $10^{-10}$ for probabilities and $10^{-9}$ for simulated time quantiles.

\key{Callbacks} Seed 522 generates the vote times. The saved log is replayed by the gate and checked by position. The paired experiment uses the Python selector event loop and records nanoseconds from a common batch origin. The checker reconstructs all due times and replies and independently aggregates 240 condition-batches and two totals. For the five repeats, \file{verify_repeats.py} checks every scheduled offset, verifies the recorded outcomes and reconstructs the ten pooled rows in \file{data/repeat_counts.csv}. Add \file{--live} to run a fresh experiment alongside the archived replay. New timestamps and counts can vary with scheduling.

\key{Queues and ticks} A pending-subset recursion checks the local-history calculation through $n=12$ for each execution constraint. The two implementations also check the totals of the first analysis and 2,796 saved small-case policy traces. The tick check covers every pair $k,t\in\{0,1,2,4,8\}$.

\subsection{Version and window checks}
\file{verify_versions.py} checks all 16 retention panels, the closed form, weighting and two borrowing controls. Appendix D specifies a second implementation of the window audit. The runner compares 21 CSV files, 16 table bodies and six figure inputs byte for byte. It checks plotted values before any optional PDF build.

Replaying the archived measurements verifies the conclusions drawn from the recorded times. Those times cannot be reconstructed from a seed. The package keeps new observations separate so that a second machine can test the timing mechanism without changing the record on which the tables rely.

\section{Window protocol and independent audit}
\subsection{Repeatable workload}
The experiment is exploratory. An initial probe suggested the unflushed readback control. We retained the entire subsequent three-run series, including slow events. The collector used Python 3.13.5, PyQt 5.15.11 and a monotonic nanosecond clock. Analysis requires no GUI. To collect an additional series, use a fresh directory per seed and the separate Qt environment in \file{surface/README.md}.

\key{Schedule} Shuffle the Cartesian product in \file{surface/spec.py} with seeds 7101, 7102 and 7103 respectively. All following offsets are in milliseconds. Open epoch 1 at zero. The four paths are keep, cancel at 7, replace at 11, or cancel at 7 and open a new epoch at 11. Relative to each opening, post three previews at 1, 5 and 9 and a final at 16. Expire at 25. Where enabled, schedule a blocking callback at 22 that waits until 28 if needed. Old callbacks remain scheduled, including that stall.

\key{Checks} Add one of $(1,2),(1,7),(10,2),(2,14)$ to each frame time for votes $A,B$. The ordered verdict patterns for $P_1,P_2,P_3,F$ are
\[
 1111,\quad1001,\quad0101,\quad0011,\quad1010,\quad1100,\quad0001,\quad0000.
\]
A one sets both bands high. For a zero, $(\text{case}+\text{epoch}+\text{version})\bmod 3$ equal to 0, 1 or 2 permits only $B$, only $A$ or neither. The pattern repeats across epochs. At offsets 2, 3 and 4, inject positive first-frame votes with the wrong digest, policy or epoch respectively. Repeat the true first-frame $A$ at 12. None of the 2,304 mismatches or 768 repeats per run contributed a new approval.

\key{Ticks and ties} Global ticks are $(8,15,24,35,39)$ or $(4,8,12,15,20,24,26,30,33,35,39)$. Callbacks use one precise single-shot timer rearmed from absolute due times. Preserve planned order even when delayed. Ties use cancel, open, expire, stall, frame, wrong digest, wrong policy, wrong epoch, $A$, $B$, repeat and tick in that order, then epoch and version. Thus replay without the clock guard also gives the ideal due-time service under these ties.

\subsection{Audit from the recorded events}
Each run has 18,560 callbacks. The primary replay applies the gate to every event and compares all five selected indices and the submitted vector with the log. A separate program reconstructs the schedule and each candidate's eligibility from its event prefix without importing the collector, gate or specification. It independently synthesizes the pixel bands, checks the compressed 61,440-byte rasters after decoding and verifies the timestamp order. Each new pre-read must equal the previous post-read. Each episode ends blank.

The archive separates admissions, transactions and requests. A transaction can change several tiles. Repainting the same tile earns no service credit. Statistics for the order-only replay are counterfactual, with no separate pixel observations. Three runs exercise timing variation on the same offscreen backend, with no physical display. The checks establish internal consistency and replayability, with external replication still open.

\subsection{One recorded transition}
Run 1, case 404 illustrates why the unit of measurement matters. The application canceled epoch 1 and opened epoch 2, whose deadline was 36 ms. A positive vote for the retired final arrived before the second approval for the new $P_2$. Only the latter advanced the active request. At event 33, $P_3$ was pending. The guard sampled 24.724 ms. Last2, Oldest and Ready selected $P_2$, while Final and Last1 remained blank. The log records the submitted vector as \file{00222}.

At event 39 all five consumers admitted the final at a guard time of 35.604 ms. The first read after paint completed at 35.861 ms and the read after flush at 36.237 ms. The expiry callback began at 36.269 ms. Its pre-read still returned the final and its last read confirmed blank at 36.466 ms. The late final read alone could not have established persistence. The subsequent pre-read did. This case was chosen after inspection to illustrate the distinction.

\end{document}